\documentclass[letterpaper]{article} 
\usepackage{aaai2027}  
\usepackage[hyphens]{url}  
\usepackage{graphicx} 
\usepackage{natbib}  
\usepackage{caption} 
\usepackage{algorithm}
\usepackage{amssymb}
\usepackage{mathtools}
\usepackage{amsthm}
\usepackage{amsmath}
\usepackage{amsfonts}
\usepackage{algpseudocode}
\usepackage{algorithm}

\usepackage[capitalize,noabbrev]{cleveref}
\usepackage{natbib}  
\usepackage[utf8]{inputenc} 
\usepackage[T1]{fontenc}    
\usepackage{url}            
\usepackage{booktabs}       
\usepackage{amsfonts}       
\usepackage{nicefrac}       
\usepackage{microtype}      

\usepackage{amsmath}
\usepackage{amssymb}
\usepackage{booktabs}
\usepackage{makecell}
\usepackage{multirow}
\usepackage{graphicx}
\usepackage{bm} 
\usepackage{bm}

\newcommand{\stat}[2]{#1$\pm$#2}

\theoremstyle{plain}

\theoremstyle{definition}

\theoremstyle{remark}

\usepackage[table]{xcolor}  

\definecolor{bestred}{RGB}{139,0,0} 
\usepackage{newfloat}
\usepackage{listings}
\DeclareCaptionStyle{ruled}{labelfont=normalfont,labelsep=colon,strut=off} 
\floatstyle{ruled}
\newfloat{listing}{tb}{lst}{}
\floatname{listing}{Listing}

\usepackage{booktabs}
\title{\includegraphics[height=1.5em]{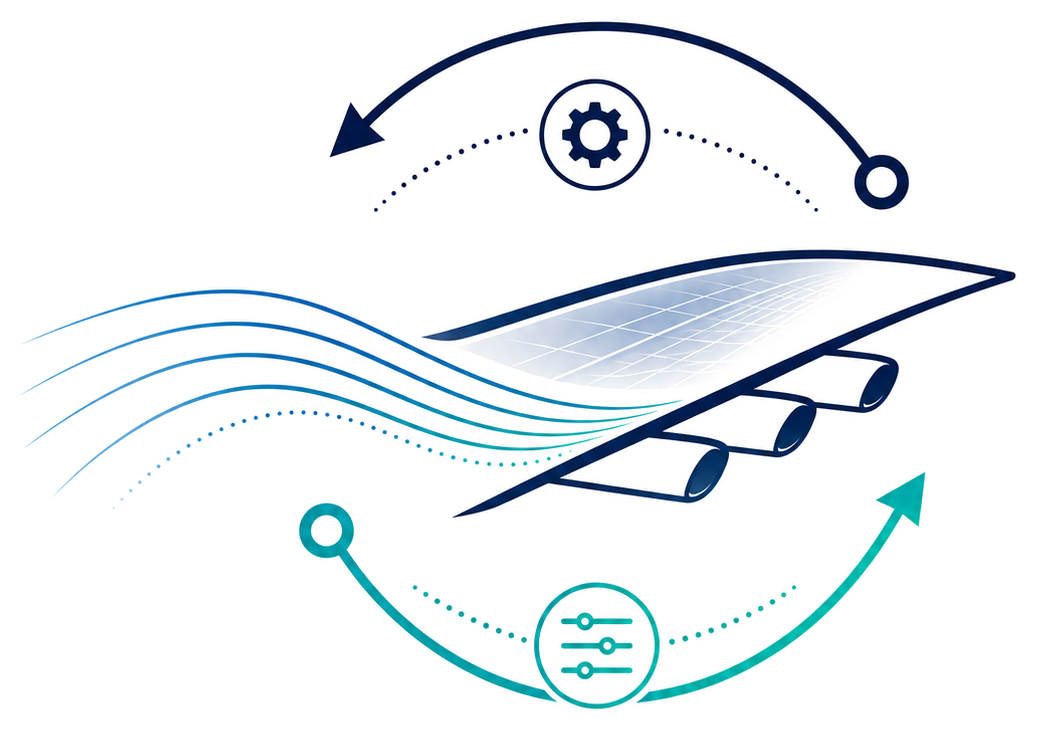} PDE-Codesign: A Unified Framework for Joint Design-Control \\
  Optimization in PDE-Governed Systems}

\author{
    Yuze Hao\textsuperscript{\rm 1},
    Linchao Zhu\textsuperscript{\rm 1},
    Yi Yang\textsuperscript{\rm 1,2}\corresponding,
    Gang Bao\textsuperscript{\rm 2}\corresponding
}

\affiliations{
    \textsuperscript{\rm 1}ReLER, The State Key Lab of Brain-Machine Intelligence, Zhejiang University, Hangzhou, China\\
    \textsuperscript{\rm 2}Institute of Fundamental and Transdisciplinary Research, Zhejiang University, Hangzhou, China\\
    yuzehao@zju.edu.cn
}

\begin{document}

\maketitle
\begin{abstract}

Design and control are two fundamental means for steering PDE-governed systems toward desired objectives. Design specifies the intrinsic configuration, while control applies time-varying interventions to regulate system evolution. Despite sharing the same objective, prior work often optimizes them sequentially, overlooking their interdependence and yielding suboptimal design-control pairs. In this work, we introduce \textbf{PDE-Codesign}, a unified policy-gradient framework that jointly learns design and control policies in PDE-governed environments. Joint learning in this setting is challenging because design and control operate at different timescales, and each design-control evaluation requires costly PDE simulation. We address the former with a temporal credit assignment strategy and a tailored update mechanism that stabilizes design learning under the evolving controller. To further improve simulation efficiency, we introduce a design-aware controller for rapid policy adaptation and a surrogate-guided design selection strategy, which allocates simulation evaluations to high-potential designs. Experiments on tightly coupled PDE tasks demonstrate that our method consistently outperforms strong baselines with fewer simulations. Code is available at \url{https://github.com/Holiday888/PDE-Codesign}.

\end{abstract}

\section{Introduction}
Partial differential equations (PDEs) serve as the mathematical foundation for a vast range of engineering and scientific systems such as aerodynamics~\cite{borggaard1997pde,guest2006topology}, heat transfer~\cite{zobeiry2021physics,cai2021physics}, and fluid-structure interactions~\cite{dowell2001modeling,gao2024predicting}. Optimizing such PDE-governed systems is crucial to many real-world applications, including improving aerodynamic stability~\cite{lyu2014aerodynamic}, reducing energy consumption in thermal management~\cite{shin2010energy}, and achieving desired spatiotemporal behaviors of physical fields~\cite{wang2019spatiotemporal}. 
\begin{figure*}[!t]
\centering
\includegraphics[width=0.95\textwidth]{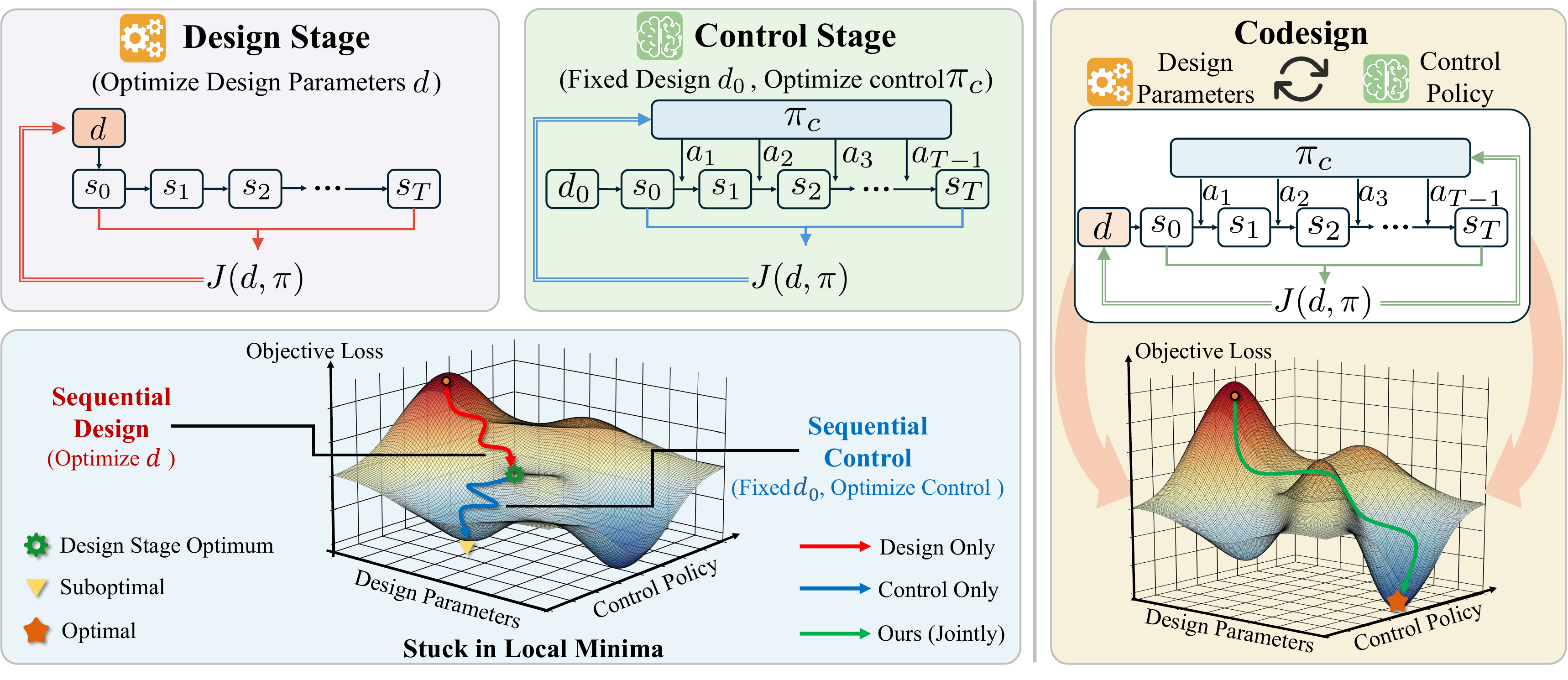}
\caption{Motivation of PDE-Codesign. Conventional methods follow a sequential pipeline (left) by first optimizing the design and then training the controller. This decoupled approach often leads to a suboptimal solution as the fixed design limits control potential. In contrast, our PDE-Codesign (right) jointly optimizes design and control, enabling exploration of design-control pairs under their shared task objective.}
\label{fig:Teaser}
\end{figure*}
To steer these systems toward desired objectives, two fundamental methods are applied: \textbf{design} and \textbf{control}. Design specifies the intrinsic configuration of the system, such as the geometry of the airfoils or the conductivity layout of a material~\cite{liu2024afbench, du2005dynamic}. Once set, this configuration remains unchanged throughout the following forward PDE simulation. In contrast, control seeks to guide the dynamic behavior of the system by applying time-varying interventions, such as external forces or boundary adjustments~\cite{bhan2024pde, fan2020reinforcement}. Despite sharing the same objective of maximizing system performance, many PDE-governed optimization pipelines still handle these two decisions sequentially. Specifically, to optimize the initial designs, a zero-control or constant-control baseline is employed to simplify the dynamics~\cite{borggaard1997pde}. Subsequently, a controller is trained to adapt to this fixed design~\cite{zheng2024transformer, gunzburger2000adjoint}. As a result, such a decoupled paradigm prevents the full exploration of the coupled design-control space, yielding suboptimal solutions. Specifically, as demonstrated in Figure~\ref{fig:Teaser}, a design that appears favorable under simplified dynamics may constrain the performance achievable after control is introduced. This motivates a PDE-focused co-design formulation that optimizes design and control under their mutual influence.

However, joint optimization in PDE environments is nontrivial due to two challenges. \textbf{1) Cross-timescale optimization under a nonstationary controller.} In a PDE rollout, the design is an episode-level decision that fixes the physical configuration for the entire simulation, whereas control consists of time-dependent actions that repeatedly intervene in the evolving state. The design therefore receives feedback only through the closed-loop trajectory produced by the controller. Consequently, as the controller continuously evolves, the same design can yield different returns, turning design optimization into an unstable moving-target problem. \textbf{2) Simulation inefficiency under expensive PDE evaluations.} Exploring the joint space of physical configurations and control strategies requires evaluating many design-control pairs, while each evaluation involves a computational forward simulation. Consequently, only a limited number of candidates can be evaluated under a fixed computational budget, necessitating simulation-efficient strategies for joint optimization.

In this work, we propose \textbf{PDE-Codesign}, a policy-gradient framework tailored to PDE-governed design-control optimization. Rather than optimizing design and control sequentially, PDE-Codesign models them as cooperative decision-making processes within a unified reinforcement learning loop. In each episode, the design policy first selects a configuration, after which the controller interacts with the PDE environment to obtain rewards, which are used to optimize both policies. To bridge their timescale mismatch, we employ trajectory-level credit assignment, assigning the accumulated rollout return to the episode-level design decision while preserving time-resolved feedback for the controller~\cite{lu2025bodygen}. We further develop a group-relative design optimization mechanism tailored to PDE co-design, which evaluates candidate designs against a dynamic group baseline to reduce return drift under the evolving controller. To improve simulation efficiency, we introduce a Design-Aware Controller that accelerates control policy adaptation to new designs and a Surrogate-Guided Design Selection strategy that ranks candidate designs and allocates expensive PDE simulations to the high-potential candidates. Together, these components enable PDE-Codesign to search the coupled design-control space with fewer PDE simulations. In summary, our contributions are threefold:

(1) A PDE-tailored policy-gradient framework that jointly optimizes design and control, with cross-timescale credit assignment and group-relative design updates to stabilize learning under an evolving controller.

(2) A simulation-efficient learning strategy that combines a Design-Aware Controller for fast adaptation across candidate designs with Surrogate-Guided Design Selection for allocating PDE simulations to high-potential candidates.

(3) Extensive experiments on diverse PDE-governed systems with strong design-control interactions, demonstrating consistent improvements over strong baselines while requiring fewer PDE simulations.

\begin{figure*}[!ht]
\centering
\includegraphics[width=0.95\textwidth]{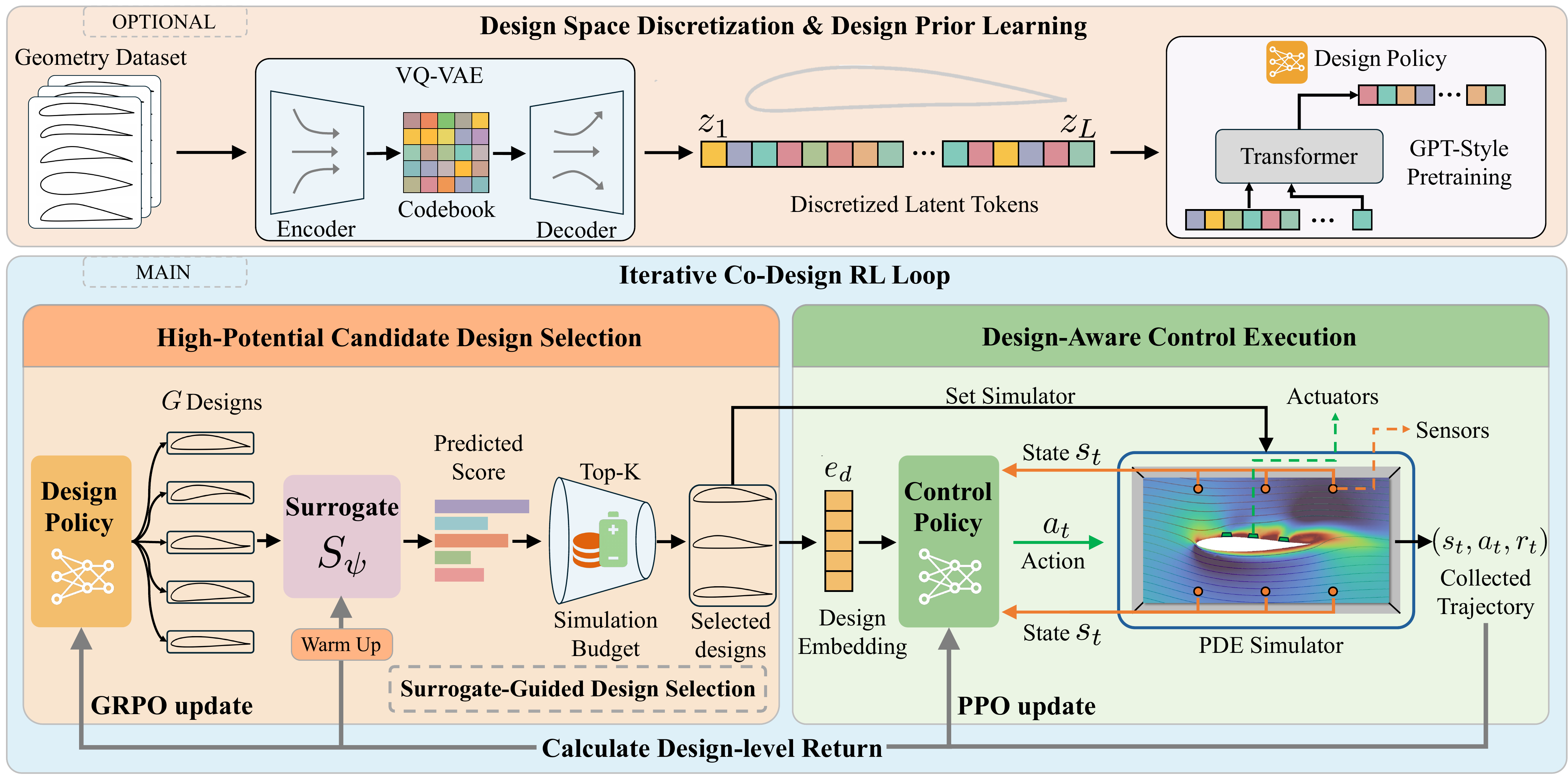}
\caption{The Pipeline of PDE-Codesign. For complex geometries, we use VQ-VAE~\cite{van2017neural} to discretize the design space and pretrain the design policy via next-token prediction. In the co-design loop, the design policy generates candidate designs, which are filtered by the surrogate model. The Design-Aware Controller then interacts with the PDE environment using the selected candidates, collecting trajectories to jointly optimize both policies.}
\label{fig:pipeline}
\end{figure*}

\section{Related Work}
\subsection{Design and Control in PDE-Governed Systems}
Design and control are two fundamental means of optimizing PDE-governed systems. Design seeks the intrinsic parameters that achieve a target objective under engineering constraints~\cite{wu2024compositional, allen2022inverse, chen2022inverse, tan2026harnessing, bao2026weak, bao2026shape}. Traditional approaches usually rely on adjoint methods~\cite{hughes2018adjoint} to compute sensitivity gradients, or sampling-based methods, such as the Cross-Entropy Method~\cite{rubinstein2004cross} or Bayesian optimization using a Gaussian process~\cite{qian2008bayesian} to explore the design space. Recent approaches further employ learned surrogates to accelerate optimization~\cite{allen2022inverse,wu2024uncertainty,tan2026points,tan2026pde}, and adopt reinforcement learning~\cite{chen2025reinforcement} or diffusion- and autoregressive-based generative modeling~\cite{wu2024compositional, hao3did, lu2026fademem, lu2024exploiting} for design synthesis. On the other hand, control focuses on regulating the PDE-governed system by applying continuous interventions~\cite{bhan2024pde, cattafesta2011actuators}. While classical frameworks, including PID~\cite{li2006pid}, MPC~\cite{garcia1989model}, adjoint method~\cite{mcnamara2004fluid}, and supervised learning~\cite{hwang2022solving} have been widely used, reinforcement learning has recently emerged as a powerful method for managing complex physical fields, offering a data-driven solution for high-dimensional control tasks~\cite{xu2022constraints, liu2023constrained, farahmand2017deep}. However, despite sharing the same objective, design and control are typically treated as two distinct problems and optimized sequentially~\cite{gunzburger2000adjoint}. In contrast, we jointly learn both policies within a unified co-design framework.

\subsection{Learning-Based Co-design}
Joint design-control optimization has been explored primarily in robotics, where morphology and control policies are optimized together through evolutionary search or reinforcement learning~\cite{sims1994evolving,hornby2001evolving,yuan2021transform2act,wang2025embodied}. In robotics, design and control optimization do not need to follow a strict two-stage order, as controllers can be evaluated and adapted as candidate morphologies evolve. In PDE-governed systems, however, the complete design must be instantiated before the time-dependent control rollout begins and subsequently shapes the entire trajectory. Consequently, design evaluation is delayed and nonstationary as the controller evolves. Moreover, evaluating each candidate requires an expensive numerical PDE simulation. To address these challenges, we develop a unified cross-timescale learning framework for stable and simulation-efficient design-control optimization.

\section{Methods}

\subsection{Problem Formulation}
\label{sec:formulation}
We consider a PDE-governed system where the dynamics are determined by both static design configuration and time-varying control inputs. Given the initial design configuration $d$ from the design space $\mathcal{D}$, at time step $t$, the system state $s_t$ evolves under the influence of control action $a_t \in \mathcal{A}$, where $\mathcal{A}$ represents the action space. The state transition follows the PDE constraints, denoted as $s_{t+1}= \mathcal{F}(s_t, d, a_t) $, where $ \mathcal{F}$ is the PDE formulation. The performance of the system is evaluated by an objective function $J$, which is usually a cumulative reward over a time horizon $T$: $ J(d, \pi_c) = \mathbb{E} \left[ \sum_{t=0}^{T-1} r(s_t, d, a_t) \right]$, where $\pi_c$ is the control policy. The goal of co-design is to maximize this objective by identifying both the optimal design configuration $d^*$ and the corresponding optimal control policy $\pi_c^*$.

In traditional solutions, design and control are regarded as two separate problems and solved sequentially, which can be formulated as a two-stage optimization problem:
\begin{equation}
\begin{aligned}
    \text{Stage 1:} \quad & \hat{d} = \arg \max_{d} J(d, \bar{\pi}_c), \\
    \text{Stage 2:} \quad & \pi_c^* = \arg \max_{\pi_c} J(\hat{d}, \pi_c),
\end{aligned}
\label{eq:sequential}
\end{equation}
where $\bar{\pi}_c$ denotes a simplified baseline control strategy, such as a constant-output policy. In Stage 1, the design is optimized under this baseline. In Stage 2, another controller is trained for this obtained design $\hat{d}$. This naive paradigm neglects the interdependency between design and control, often leading to suboptimal results. In this work, we leverage an RL-based framework and jointly optimize both:
\begin{equation}
    \pi_c^*, d^* = \arg \max_{\pi_c, d} J(d, \pi_c(\cdot|d)).
    \label{eq:joint}
\end{equation}
While sequential optimization suffices for weakly coupled objectives and adjoint methods require differentiable solvers, this formulation generalizes to strongly coupled design-control spaces without relying on solver gradients.

\subsection{The PDE-Codesign Framework}
\label{sec:framework}

Formally, we model the PDE-Codesign problem as an augmented Markov Decision Process (MDP) described by the 6-tuple $\mathcal{M} = (\widetilde{\mathcal{S}}, \mathcal{A}, \mathcal{P}, \mathcal{R}, \mathcal{D}, \Phi)$, where $\Phi \in \{\texttt{Design}, \texttt{Control}\}$ is a phase indicator, $\mathcal{D}$ is the design space, and $\mathcal{S}$ denotes the physical PDE state space. To distinguish the augmented state space $\widetilde{\mathcal{S}}$ from $\mathcal{S}$, the augmented state is defined as $\widetilde{s} = z_{<\ell}$ when $\Phi = \texttt{Design}$ (the generated design token prefix at step $\ell$) and $\widetilde{s} = (d, s_t)$ when $\Phi = \texttt{Control}$, where $d \in \mathcal{D}$ and $s_t \in \mathcal{S}$. The phase-conditioned action space $\mathcal{A}(\Phi)$ consists of design actions $a \in \mathcal{A}(\texttt{Design})$ that append tokens to $z_{<\ell}$, and control actions $a_t \in \mathcal{A}(\texttt{Control})$ applied to the PDE system. Under the transition dynamics $\mathcal{P}$, once the design token sequence is completed, it is mapped to a design $d$, the PDE is initialized at $s_0$, and $\Phi$ switches to $\texttt{Control}$. Thereafter, $d$ remains fixed while the physical state evolves via $s_{t+1} = \mathcal{F}(s_t, d, a_t)$. Here, $\mathcal{R}$ denotes the reward function, and our objective is to maximize the co-design objective $J(d, \pi_c)$ in Eq.~\ref{eq:joint}.

We model the combined action space with two policies executed sequentially in each co-design iteration (Figure~\ref{fig:pipeline}): a design policy $\pi_d$ that generates a candidate design $d$, followed by a control policy $\pi_c$ that interacts with the PDE environment to collect trajectories and rewards.

\textbf{Generative Design Policy.}
The design space $\mathcal{D}$ in PDE-governed systems can vary from simple parameters to complex geometries. To handle this diversity within one framework, we formulate the design stage as a sequence generation task. Specifically, we represent a design configuration as an
autoregressive sequence $z = (z_1, z_2, \dots, z_L)$. For high-dimensional geometries, we employ a VQ-VAE~\cite{van2017neural} to compress and discretize the design $d$ into latent tokens. For simple parametric designs, the parameters are directly treated as tokens. Under this unified representation, the design policy $\pi_d$ is initialized as a Transformer~\cite{vaswani2017attention} that can generate design token by token:
\begin{equation}
    \pi_d(d) = \prod_{\ell=1}^{L} p(z_\ell  \mid z_{<\ell}).
\end{equation}
In this context, the design action is formalized as predicting the next token. Regarding the training strategy, for high-dimensional geometries, we warm-start the model by pretraining on valid designs. On the other hand, for simple parametric designs, we directly utilize an autoregressive policy initialized from scratch and optimize it purely with RL.

\textbf{Control Policy.} 
After obtaining the generated design $d$, we switch to the control stage $\Phi=\texttt{Control}$ and initialize the PDE simulation environment with generated designs. In this stage, the control policy $\pi_c$ directly interacts with the environment by outputting actions $a_t$ based on the current PDE state $s_t$ and the fixed design $d$:
\begin{equation}
\begin{aligned}
    a_t &\sim \pi_c(s_t, d).
\end{aligned}
\end{equation}
After interaction for a  horizon $T$, we can obtain a trajectory $\tau=\{(s_t,a_t,r_t)\}_{t=0}^{T-1}$.

\begin{figure*}[!ht]
\centering
\includegraphics[width=\textwidth]{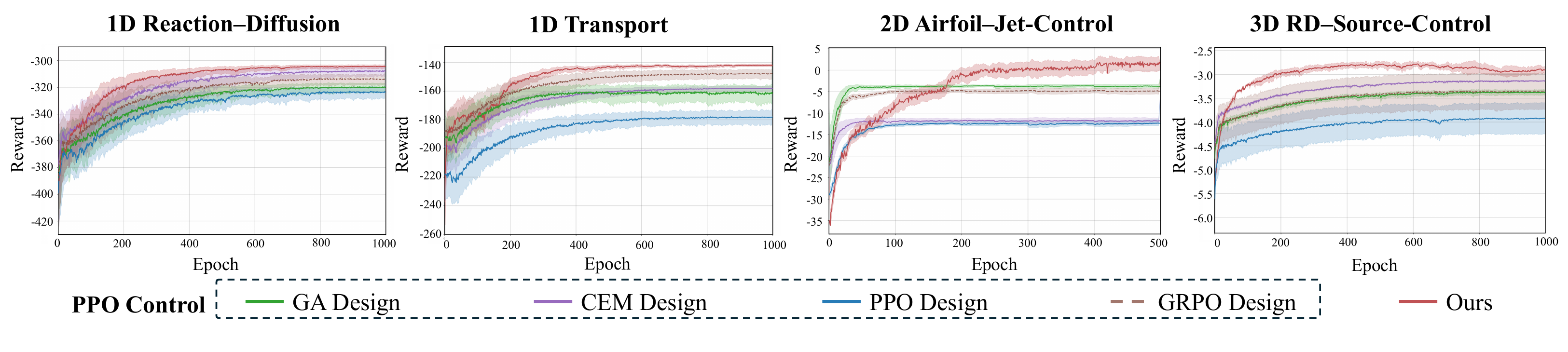}
\caption{Performance of PDE-Codesign and different sequential optimization methods on coupled design-control tasks, with shaded regions indicating the standard error over three random seeds. All methods use the same number of PDE simulation steps per epoch during the plotted stage. Sequential baselines additionally start from separately pre-optimized designs, whose design-stage costs are excluded.
}
\label{fig:Main_result}
\end{figure*}
\begin{table*}[!ht]
\footnotesize
\centering
\setlength{\tabcolsep}{2.5pt}
\renewcommand{\arraystretch}{1.12}
\begin{tabular}{@{}l cc cc cc cc@{}}
\toprule
\textbf{Method} &
\multicolumn{2}{c}{\textbf{1D Reaction-Diffusion}} &
\multicolumn{2}{c}{\textbf{1D Transport}} &
\multicolumn{2}{c}{\textbf{2D Airfoil-Jet-Control}} &
\multicolumn{2}{c}{\textbf{3D RD--Source-Control}} \\
\cmidrule(lr){2-3}\cmidrule(lr){4-5}
\cmidrule(lr){6-7}\cmidrule(lr){8-9}
\textbf{(Design, Control)}
& \textbf{Static}$\uparrow$ & \textbf{w/ Ctrl}$\uparrow$
& \textbf{Static}$\uparrow$ & \textbf{w/ Ctrl}$\uparrow$
& \textbf{Static}$\uparrow$ & \textbf{w/ Ctrl}$\uparrow$
& \textbf{Static}$\uparrow$ & \textbf{w/ Ctrl}$\uparrow$ \\
\midrule
\textbf{CEM + PPO}
& \stat{-400.57}{0.01} & \stat{-307.91}{1.56}
& \stat{-262.35}{0.01} & \stat{-158.05}{0.64}
& \stat{-20.05}{0.20}  & \stat{-11.72}{0.23}
& \stat{-3.68}{0.01}   & \stat{-3.27}{0.01} \\

\textbf{GA + PPO}
& \stat{-411.08}{0.01} & \stat{-319.98}{1.56}
& \stat{-256.26}{0.01} & \stat{-160.86}{2.28}
& \stat{-17.17}{0.01}  & \stat{-3.64}{0.09}
& \stat{-3.72}{0.01}   & \stat{-3.38}{0.04} \\

\textbf{PPO + PPO}
& \stat{-412.92}{1.10} & \stat{-323.64}{1.92}
& \stat{-278.13}{0.35} & \stat{-175.59}{0.84}
& \stat{-25.62}{1.22}  & \stat{-12.22}{1.13}
& \stat{-4.35}{0.04}   & \stat{-3.93}{0.31} \\

\textbf{GRPO + PPO}
& \stat{-404.92}{1.10} & \stat{-314.51}{1.94}
& \stat{-250.19}{0.05} & \stat{-146.69}{0.80}
& \stat{\textbf{-12.97}}{1.57} & \stat{-4.96}{1.56}
& \stat{-3.75}{0.12}   & \stat{-3.49}{0.17} \\
\midrule
\midrule
\textbf{Ours}
& \stat{\textbf{-400.16}}{0.13} & \stat{\textbf{-304.38}}{0.63}
& \stat{\textbf{-247.60}}{0.22} & \stat{\textbf{-141.98}}{0.40}
& \stat{-13.82}{1.77}           & \stat{\textbf{2.06}}{0.54}
& \stat{\textbf{-3.56}}{0.07}   & \stat{\textbf{-2.83}}{0.03} \\
\bottomrule
\end{tabular}
\caption{\textbf{Quantitative comparison against sequential
optimization baselines.} We report mean objective scores
$\pm$ standard deviations over 128 evaluation samples. ``Static'' denotes performance under fixed
control inputs, while ``w/ Ctrl'' denotes performance
with the trained controller. The best mean score in each
column is highlighted in bold.}
\label{table:main}
\end{table*}

\textbf{Co-design Optimization.}
With the collected trajectories, we leverage an Actor-Critic paradigm~\cite{konda1999actor} for policy optimization. The key challenge lies in credit assignment across different timescales. Each design is sampled once before the rollout and shapes the entire system trajectory, whereas rewards are generated sequentially through control interactions. To construct a learning signal for design optimization, inspired by~\cite{lu2025bodygen}, we cumulate the control stage return back to the corresponding design. Specifically, for each generated design $d_i$ with the sampled trajectory $\tau_i$, we compute the accumulated return as:
\begin{equation}
U_i = \sum_{t=0}^{T-1} r_t^{(i)},
\label{eq:return_i}
\end{equation}
and treat $U_i$ as the trajectory-level supervision signal for the design. Using this credit assignment, we update both $\pi_c$ and $\pi_d$ using a clipped surrogate objective~\cite{schulman2017proximal}:
\begin{equation}
\mathcal{L}_{\text{policy}}
=-\mathbb{E}\!\left[
\min\!\Big(\rho\hat{A},\ \text{clip}(\rho,1-\epsilon,1+\epsilon)\hat{A}\Big)
\right],
\label{eq:unified_clip}
\end{equation}
where $\rho$ represents the importance sampling ratio between the current policy and the old policy, and the advantage $\hat{A}$ is computed specifically to address the distinct nature of each stage. For the control stage ($\Phi=\texttt{Control}$), rewards are dense along the trajectory, so we train a control critic model $V^c(s_t,d)$ and compute step-wise advantages by standard GAE~\cite{schulman2015high}:
\begin{equation}
\begin{aligned}
\delta_t &= r_t+\gamma V^c(s_{t+1},d)-V^c(s_t,d), \\
\hat{A}^{c}_t &= \delta_t+(\gamma\lambda) \hat{A}^{c}_{t+1},
\end{aligned}
\label{eq:control_instantiation}
\end{equation} 
where $\gamma$ and $\lambda$ are the discount factor and exponential decay weight for GAE, respectively. In contrast, the design stage ($\Phi=\texttt{Design}$) lacks intermediate rewards and faces non-stationary learning signals because the evolving controller will change the cumulated reward. To mitigate the resulting distribution drift, we define the design advantage using group-normalized returns~\cite{shao2024deepseekmath}:
\begin{equation}
\begin{aligned}
\bar{U} &= \frac{1}{|\mathcal{I}|}\sum_{i=1}^{|\mathcal{I}|} U_i,\\
\hat{A}^{d}_i &= \frac{U_i-\bar{U}}{\sigma_U},
\end{aligned}
\label{eq:design_instantiation}
\end{equation}
where $\mathcal{I}$ denotes a group of sampled designs, and $\sigma_U$ is the within-group standard deviation. 

\subsection{Sample-Efficient Acceleration Mechanisms}
\label{sec:accel}
Applying PDE simulation as an RL environment is computationally expensive, making sample efficiency the primary bottleneck. We further introduce two mechanisms: (i) a Design-Aware Controller that conditions the control policy on design tokens to facilitate adaptation across designs, and (ii) a Surrogate-Guided Design Selection strategy that allocates more computation to high-potential designs.

\textbf{Design-Aware Controller.}
In PDE-governed systems, the design $d$ fundamentally changes the state transition dynamics. A standard RL controller that only considers the state $s_t$ cannot model this design variation, which often makes the controller updates unstable and slow. While robotic approaches often unify design and control via Graph Neural Networks~\cite{yuan2021transform2act}, such morphology-specific graph encodings do not directly transfer to the heterogeneous PDE representations considered here. Instead, we utilize the design tokens $z$ as a compact design representation. Specifically, we first extract the design embedding $e_d= f_{\text{tok}}(z)$ and encode the state feature using another encoder $h_t=f_{\text{obs}}(s_t)$. We then fuse design features into the controller with a lightweight adapter:
\begin{equation}
\begin{aligned}
\tilde{h}_t = h_t &+ W e_d,\qquad \\
a_t \sim \pi_c(s_t, d)&=\texttt{MLP}_c(\tilde{h}_t),
\end{aligned}
\label{eq:design_aware_controller}
\end{equation}
where $W$ is a learnable projection matrix.

\begin{figure*}[!ht]
\centering
\includegraphics[width=\textwidth]{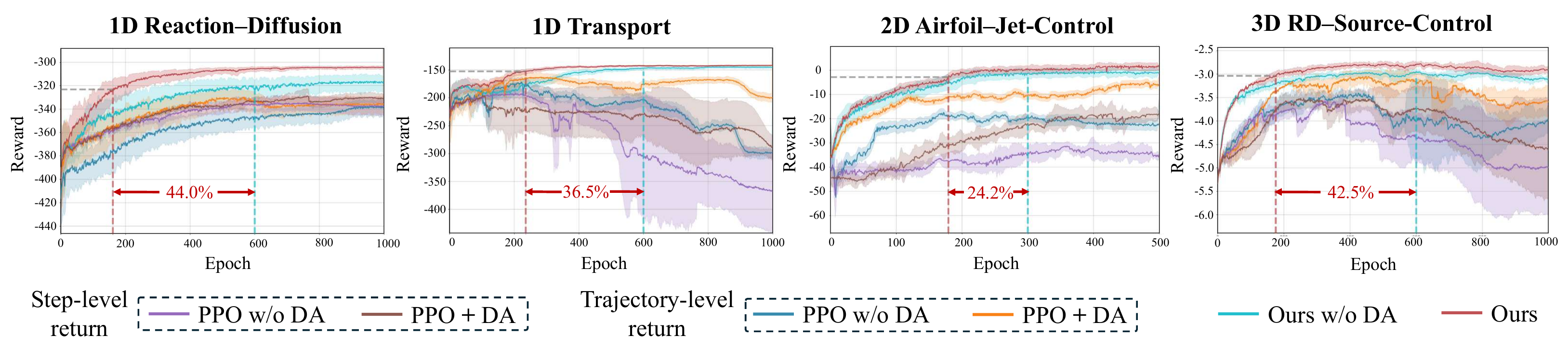}
\caption{Ablation study on the design policy and controller architecture. Shaded regions indicate the standard error over three random seeds. All evaluations use matched simulation budgets, with the same number of simulation steps per epoch across methods. The red interval highlights the percentage of simulation steps saved by our method.}
\label{fig:Token_Aware}
\end{figure*}

\textbf{Surrogate-Guided Design Selection.}
As the PDE simulation can be computationally expensive, the core idea is to reduce unnecessary simulations and allocate the budget to designs with higher potential. To achieve this, we introduce a lightweight surrogate model to serve as a selection filter. Specifically, to train our surrogate model, we reuse the token feature extractor $f_{\text{tok}}$ from the control policy. Then we directly use the obtained feature to predict a design quality score:
\begin{equation}
\hat{U}(d) = S_{\psi}(e_d) = \texttt{MLP}_{\text{sur}}(\texttt{stop\_grad}(f_{\text{tok}}(z))).
\label{eq:surrogate_pred}
\end{equation}
Here, instead of directly predicting the exact returns, we formulate the surrogate training as a pairwise ranking task to learn the relative score~\cite{burges2005learning}. Furthermore, to train the surrogate model, we update it concurrently with the RL policies using newly collected rollout data. At each iteration of the co-design loop, we first sample a large batch of candidates $\{d_i\}_{i=1}^{G}\sim\pi_d$. Then we use the surrogate model to compute the predicted score $\hat{U}(d_i)$, and select the top-$K$ candidates $\mathcal{I}=\text{TopK}(\{\hat{U}(d_i)\}_{i=1}^{G},K)$, and only run PDE simulation for $\{d_i\}_{i\in\mathcal{I}}$. Importantly, we do not apply this strategy at the beginning of the co-design loop. Instead, we run an initial warm-up stage to collect exploratory data so that noisy early rankings do not exclude promising designs. Although filtering optimizes a surrogate-filtered training distribution rather than the original unfiltered objective, matched-budget evaluations confirm its net benefit. Further surrogate details, ranking diagnostics, and warm-up and candidate-budget ($K$) ablations are provided in the Appendix.

\subsection{Implementation Details}
\label{sec:implementation}
For complex geometries, we use VQ-VAE~\cite{van2017neural} to compress the designs into latent tokens. The encoder and decoder are implemented as MLPs with ReLU activations, and the codebook is updated using EMA. The total loss combines reconstruction, commitment, entropy, smoothness, and closure terms, with entropy promoting diverse codebook usage and the latter two regularizing airfoil geometry. For design policy, we adopt a unified GPT-style Transformer architecture to model both geometry tokens and parametric designs. For continuous parameters, we further leverage a linear input projection and a Gaussian output head to predict both mean and log-standard deviation. For the control policy, we directly use an MLP architecture to process the fused feature of design and state. Finally, to train the surrogate model, we minimize a pairwise RankNet-style~\cite{burges2005learning} logistic ranking loss. More implementation details of PDE-Codesign are included in the Appendix.

\section{Experimental Environments}
Existing PDE benchmarks typically study inverse design~\cite{elrefaie2024drivaernet++,sung2025blendednet++} or control~\cite{bhan2024pde} separately. We construct four co-design environments by extending PDE control tasks with learnable physical designs. \textbf{1D Reaction-Diffusion}~\cite{bhan2024pde} optimizes a spatial coefficient field and boundary actuation for target-state tracking. \textbf{1D Transport}~\cite{bhan2024pde} optimizes the recirculation profile and boundary input for stabilization and state tracking. \textbf{2D Airfoil-Jet-Control}~\cite{zheng2024transformer} optimizes airfoil geometry and surface-jet actuation to maximize lift and minimize drag. \textbf{3D Reaction-Diffusion Source-Control} optimizes a volumetric reaction field and distributed source control for structured field tracking. Across tasks, rewards reflect physical PDE objectives (tracking error, control effort, and lift minus drag). Full PDE formulations and solver setups are provided in the Appendix.

\section{Experiments}
In the experiments, we aim to answer the following questions: (1) Does PDE-Codesign outperform conventional pipelines (design first, then control) in discovering high-quality design-control pairs? (2) Do trajectory-level credit assignment and group-relative design updates stabilize cross-timescale optimization under an evolving controller, and does the Design-Aware Controller improve adaptation across candidate designs? (3) Does the surrogate-guided design selection strategy help with sample efficiency under expensive PDE simulation? To answer these questions, we evaluate all methods on the four representative PDE-governed tasks and report task-specific objective metrics for each environment.

In the following sections, we first compare our method with conventional sequential pipelines. We then conduct ablation studies on the design credit-assignment strategy, design-policy update rule, and controller architecture by comparing step-level PPO, trajectory-level PPO, group-relative design updates, and different controller variants. Finally, we evaluate whether Surrogate-Guided Design Selection improves simulation efficiency under expensive PDE rollouts. Additional experimental results are provided in the Appendix.

\begin{figure*}[!ht]
\centering
\includegraphics[width=\textwidth]{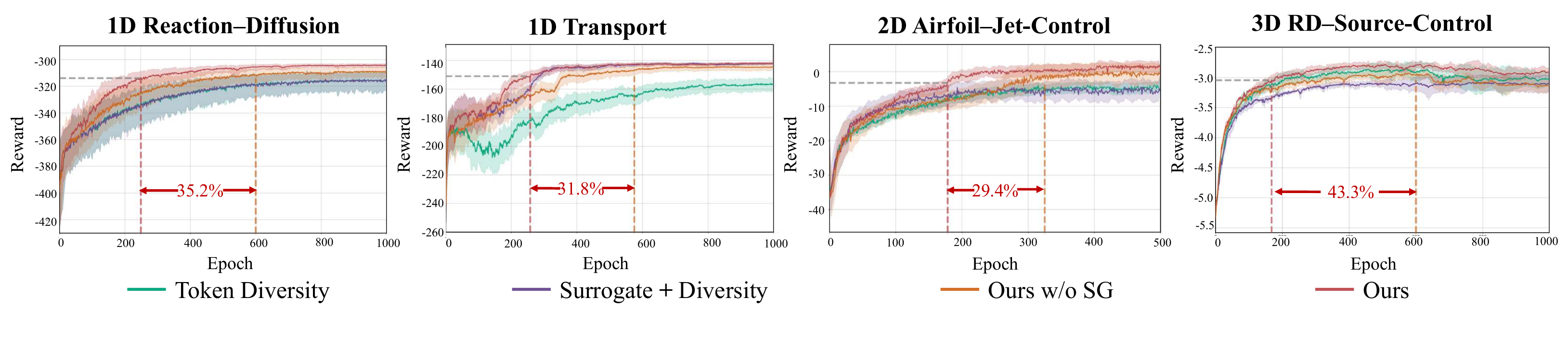}
\caption{Ablation study on Surrogate-Guided Selection. Shaded regions indicate the standard error over three random seeds. All evaluations use matched simulation budgets, with the same number of simulation steps per epoch across methods. The red interval highlights the percentage of simulation steps saved by our method.}
\label{fig:Surrogate}
\end{figure*}

\subsection{Main Results: Comparison with Sequential Baselines}
\label{sec:mian_exp}
In this experiment, we evaluate our method against conventional sequential optimization strategies described in Eq.~\ref{eq:sequential}, which first optimize the design and then train a controller for the fixed design. To obtain the static design candidates, where no trained controller is available, we adopt task-specific control settings. We use zero control for 2D Airfoil-Jet-Control to evaluate passive aerodynamic performance~\cite{jameson2003aerodynamic}, and a constant input for 1D Reaction-Diffusion, 1D Transport, and 3D RD-Source-Control, with fixed-control sensitivity reported in the Appendix. We consider Genetic Algorithm (GA), Cross-Entropy Method (CEM), PPO, and GRPO as design optimizers, while using PPO for controller training across all sequential baselines. To construct strong comparisons, each design optimizer is run until convergence. All methods use the same number of PDE simulation steps per epoch, with total runtimes in the Appendix.

Figure~\ref{fig:Main_result} reports the controller-training curves of the sequential baselines and the complete co-design process of our method. PDE-Codesign achieves the best objective across all tasks and outperforms the second-best method by a substantial margin, particularly on 2D Airfoil-Jet-Control, where stronger design-control coupling makes static performance less predictive of closed-loop performance and yields the largest co-design gain. Despite starting with a lower initial return due to the absence of design pre-optimization, our method surpasses sequential strategies within a limited number of epochs, demonstrating its efficiency in discovering high-quality design-control pairs.

We further provide the quantitative comparisons between our method and the baselines in Table~\ref{table:main}. In the table, the metric \textbf{Static} indicates the objective score for designs evaluated under the static control signals, while \textbf{With Control} indicates the final performance after coupling the design with the trained controller. As demonstrated, PDE-Codesign consistently outperforms all sequential baselines in the `With Control' scenarios, verifying the advantage of co-optimization. Surprisingly, although our designs are not directly optimized for the fixed-control condition, they remain competitive with designs specifically optimized for that setting. More visualization results and evaluation are presented in the Appendix.

\subsection{Ablation Study: Design Credit Assignment and Controller Adaptation}
\label{sec:controller}
We disentangle design credit assignment, group-relative updates, and the Design-Aware (DA) Controller. Figure~\ref{fig:Token_Aware} compares three design-policy update strategies, each with and without the DA branch. Step-level PPO adapts Transform2Act-style co-design~\cite{yuan2021transform2act} by treating design generation and control execution as a single trajectory, where design tokens are zero-reward steps whose advantages are estimated by GAE from subsequent control rewards. Trajectory-level PPO adapts BodyGen-style updates~\cite{lu2025bodygen} by assigning the accumulated rollout return to the sampled design and optimizing the design policy with PPO. Our group-relative update uses the same trajectory-level return but normalizes each design against other candidates in the group to reduce return drift under the evolving controller~\cite{shao2024deepseekmath}. All variants use the same PDE simulation budget.

As demonstrated in the figure, the step-level PPO variants exhibit substantially wider standard-error regions and large performance fluctuations across random seeds, particularly on 1D Transport and 3D RD-Source-Control, indicating unstable credit assignment to the episode-level design decision. Assigning the complete rollout return through trajectory-level PPO markedly narrows the error regions and improves both convergence and final performance. Group-relative design updates further produce smoother learning curves and stronger results by reducing sensitivity to return drift under the evolving controller. Furthermore, the inclusion of the Design-Aware mechanism provides consistent performance gains and enhanced sample efficiency. To quantify this, we identify the converged reward achieved by the `Ours w/o DA' baseline and calculate the number of steps required for our full method to reach this same performance level. As illustrated by the red interval in Figure~\ref{fig:Token_Aware}, the Design-Aware controller significantly accelerates the learning process and reduces the required training epochs by 44.0\%, 36.5\%, 24.2\%, and 42.5\% across the four tasks, respectively.

\subsection{Ablation Study: Surrogate-Guided Selection}
\label{sec:surrogate}
We validate Surrogate-Guided Design Selection against three selection baselines. For the `Token Diversity' baseline, we measure each design's diversity using its cosine distance to the nearest neighbor within the same batch and select the top-$K$ most diverse candidates. For the `Surrogate + Diversity' baseline, inspired by~\cite{he2025gardo}, we balance exploration and exploitation using the product of design diversity and the predicted surrogate score as the final ranking metric. Additionally, we include an `Ours w/o SG' baseline, which randomly selects candidates from the design policy outputs.

Figure~\ref{fig:Surrogate} shows that our surrogate-guided strategy achieves the fastest convergence and highest final reward across all four tasks by prioritizing high-potential designs for PDE evaluation. In contrast, compared with diversity-based baselines, we observe that simply enforcing token diversity does not lead to a performance boost. Moreover, combining diversity with the surrogate score offers no clear advantage over surrogate-only ranking. Compared with random selection, the surrogate mechanism also substantially improves simulation efficiency. To quantify this, we identify the converged reward achieved by the `Ours w/o SG' baseline and measure the number of training epochs required for our full method to attain this equivalent performance level. As annotated in the figure, our method reduces the training epochs required to reach the baseline converged performance by 35.2\%, 31.8\%, 29.4\%, and 43.3\% across the four tasks, respectively.

\section{Conclusion}
We presented \textbf{PDE-Codesign}, a unified reinforcement learning framework that jointly learns the design and control policies. By formulating the task as a joint optimization problem, we address the limitations of conventional sequential optimization paradigms, where the design-stage optima often constrain the downstream control performance. To address cross-timescale optimization under an evolving controller, we combine trajectory-level credit assignment with group-relative design updates for stable design learning. Furthermore, to improve sample efficiency, we introduced a Design-Aware Controller to facilitate policy adaptation and a Surrogate-Guided Selection mechanism to allocate the computational budget to high-potential candidates. Extensive experiments across diverse design-control coupled scenarios demonstrate that our approach consistently outperforms strong sequential baselines, achieving superior performance with significantly improved sample efficiency. Together, these results demonstrate the potential of unified co-design for exploring coupled design-control spaces in PDE systems.

\section*{Acknowledgments}
This work was supported by the Fundamental and Interdisciplinary Disciplines Breakthrough Plan of the Ministry of Education of China (JYB2025XDXM103) and partially supported by the CCF-Baidu Open Fund.

\bibliography{aaai2027}

@string{nips={Advances in Neural Information Processing Systems (NeurIPS)}}

@string{icml={International Conference on Machine Learning (ICML)}}

@string{aaai={Proceedings of the AAAI Conference on Artificial Intelligence}}

@article{borggaard1997pde,
  title={A PDE sensitivity equation method for optimal aerodynamic design},
  author={Borggaard, Jeff and Burns, John},
  journal={Journal of Computational Physics},
  volume={136},
  number={2},
  pages={366--384},
  year={1997},
  publisher={Elsevier}
}

@article{guest2006topology,
  title={Topology optimization of creeping fluid flows using a Darcy--Stokes finite element},
  author={Guest, James K and Pr{\'e}vost, Jean H},
  journal={International journal for numerical methods in engineering},
  volume={66},
  number={3},
  pages={461--484},
  year={2006},
  publisher={Wiley Online Library}
}

@article{zobeiry2021physics,
  title={A physics-informed machine learning approach for solving heat transfer equation in advanced manufacturing and engineering applications},
  author={Zobeiry, Navid and Humfeld, Keith D},
  journal={Engineering Applications of Artificial Intelligence},
  volume={101},
  pages={104232},
  year={2021},
  publisher={Elsevier}
}

@article{cai2021physics,
  title={Physics-informed neural networks for heat transfer problems},
  author={Cai, Shengze and Wang, Zhicheng and Wang, Sifan and Perdikaris, Paris and Karniadakis, George Em},
  journal={Journal of Heat Transfer},
  volume={143},
  number={6},
  pages={060801},
  year={2021},
  publisher={American Society of Mechanical Engineers}
}

@article{dowell2001modeling,
  title={Modeling of fluid-structure interaction},
  author={Dowell, Earl H and Hall, Kenneth C},
  journal={Annual review of fluid mechanics},
  volume={33},
  number={1},
  pages={445--490},
  year={2001},
  publisher={Annual Reviews 4139 El Camino Way, PO Box 10139, Palo Alto, CA 94303-0139, USA}
}

@article{gao2024predicting,
  title={Predicting fluid--structure interaction with graph neural networks},
  author={Gao, Rui and Jaiman, Rajeev K},
  journal={Physics of Fluids},
  volume={36},
  number={1},
  year={2024},
  publisher={AIP Publishing}
}

@article{lyu2014aerodynamic,
  title={Aerodynamic design optimization studies of a blended-wing-body aircraft},
  author={Lyu, Zhoujie and Martins, Joaquim RRA},
  journal={Journal of Aircraft},
  volume={51},
  number={5},
  pages={1604--1617},
  year={2014},
  publisher={American Institute of Aeronautics and Astronautics}
}

@article{shin2010energy,
  title={Energy-optimal dynamic thermal management: Computation and cooling power co-optimization},
  author={Shin, Donghwa and Chung, Sung Woo and Chung, Eui-Young and Chang, Naehyuck},
  journal={IEEE Transactions on Industrial Informatics},
  volume={6},
  number={3},
  pages={340--351},
  year={2010},
  publisher={IEEE}
}

@article{wang2019spatiotemporal,
  title={Spatiotemporal thermal field modeling using partial differential equations with time-varying parameters},
  author={Wang, Di and Liu, Kaibo and Zhang, Xi},
  journal={IEEE Transactions on Automation Science and Engineering},
  volume={17},
  number={2},
  pages={646--657},
  year={2019},
  publisher={IEEE}
}

@article{liu2024afbench,
  title={Afbench: A large-scale benchmark for airfoil design},
  author={Liu, Jian and Wu, Jianyu and Xie, Hairun and Zhang, Guoqing and Wang, Jing and Liu, Wei and Ouyang, Wanli and Jiang, Junjun and Liu, Xianming and Tang, Shixiang and others},
  journal={Advances in Neural Information Processing Systems},
  volume={37},
  pages={82757--82780},
  year={2024}
}

@article{du2005dynamic,
  title={Dynamic PDE-based surface design using geometric and physical constraints},
  author={Du, Haixia and Qin, Hong},
  journal={Graphical Models},
  volume={67},
  number={1},
  pages={43--71},
  year={2005},
  publisher={Elsevier}
}

@inproceedings{bhan2024pde,
  title={Pde control gym: A benchmark for data-driven boundary control of partial differential equations},
  author={Bhan, Luke and Bian, Yuexin and Krstic, Miroslav and Shi, Yuanyuan},
  booktitle={6th Annual Learning for Dynamics \& Control Conference},
  pages={1083--1095},
  year={2024},
  organization={PMLR}
}

@article{fan2020reinforcement,
  title={Reinforcement learning for bluff body active flow control in experiments and simulations},
  author={Fan, Dixia and Yang, Liu and Wang, Zhicheng and Triantafyllou, Michael S and Karniadakis, George Em},
  journal={Proceedings of the National Academy of Sciences},
  volume={117},
  number={42},
  pages={26091--26098},
  year={2020},
  publisher={National Academy of Sciences}
}

@article{zheng2024transformer,
  title={Transformer-based in-context policy learning for efficient active flow control across various airfoils},
  author={Zheng, Changdong and Xie, Fangfang and Ji, Tingwei and Zhou, Hongjie and Zheng, Yao},
  journal={Journal of Fluid Mechanics},
  volume={1001},
  pages={A53},
  year={2024},
  publisher={Cambridge University Press}
}

@article{gunzburger2000adjoint,
  title={Adjoint equation-based methods for control problems in incompressible, viscous flows},
  author={Gunzburger, Max},
  journal={Flow, Turbulence and Combustion},
  volume={65},
  number={3},
  pages={249--272},
  year={2000},
  publisher={Springer}
}

@article{shao2024deepseekmath,
  title={Deepseekmath: Pushing the limits of mathematical reasoning in open language models},
  author={Shao, Zhihong and Wang, Peiyi and Zhu, Qihao and Xu, Runxin and Song, Junxiao and Bi, Xiao and Zhang, Haowei and Zhang, Mingchuan and Li, YK and Wu, Yang and others},
  journal={arXiv preprint arXiv:2402.03300},
  year={2024}
}

@article{wu2024compositional,
  title={Compositional generative inverse design},
  author={Wu, Tailin and Maruyama, Takashi and Wei, Long and Zhang, Tao and Du, Yilun and Iaccarino, Gianluca and Leskovec, Jure},
  journal={arXiv preprint arXiv:2401.13171},
  year={2024}
}

@article{allen2022inverse,
  title={Inverse design for fluid-structure interactions using graph network simulators},
  author={Allen, Kelsey and Lopez-Guevara, Tatiana and Stachenfeld, Kimberly L and Sanchez Gonzalez, Alvaro and Battaglia, Peter and Hamrick, Jessica B and Pfaff, Tobias},
  journal=nips,
  volume={35},
  pages={13759--13774},
  year={2022}
}

@article{chen2022inverse,
  title={Inverse design of two-dimensional airfoils using conditional generative models and surrogate log-likelihoods},
  author={Chen, Qiuyi and Wang, Jun and Pope, Phillip and Chen, Wei and Fuge, Mark},
  journal={Journal of Mechanical Design},
  volume={144},
  number={2},
  pages={021712},
  year={2022},
  publisher={American Society of Mechanical Engineers}
}

@article{hughes2018adjoint,
  title={Adjoint method and inverse design for nonlinear nanophotonic devices},
  author={Hughes, Tyler W and Minkov, Momchil and Williamson, Ian AD and Fan, Shanhui},
  journal={ACS Photonics},
  volume={5},
  number={12},
  pages={4781--4787},
  year={2018},
  publisher={ACS Publications}
}

@book{rubinstein2004cross,
  title={The cross-entropy method: a unified approach to combinatorial optimization, Monte-Carlo simulation and machine learning},
  author={Rubinstein, Reuven Y and Kroese, Dirk P},
  year={2004},
  publisher={Springer Science \& Business Media}
}

@article{qian2008bayesian,
  title={Bayesian hierarchical modeling for integrating low-accuracy and high-accuracy experiments},
  author={Qian, Peter ZG and Wu, CF Jeff},
  journal={Technometrics},
  volume={50},
  number={2},
  pages={192--204},
  year={2008},
  publisher={Taylor \& Francis}
}

@inproceedings{wu2024uncertainty,
  title={Uncertainty quantification for forward and inverse problems of pdes via latent global evolution},
  author={Wu, Tailin and Neiswanger, Willie and Zheng, Hongtao and Ermon, Stefano and Leskovec, Jure},
  booktitle=aaai,
  volume={38},
  number={1},
  pages={320--328},
  year={2024}
}

@inproceedings{hao3did,
  title={3DID: Direct 3D Inverse Design for Aerodynamics with Physics-Aware Optimization},
  author={Hao, Yuze and Zhu, Linchao and Yang, Yi},
  booktitle=nips,
  year = {2025}
}

@article{cattafesta2011actuators,
  title={Actuators for active flow control},
  author={Cattafesta III, Louis N and Sheplak, Mark},
  journal={Annual Review of Fluid Mechanics},
  volume={43},
  number={1},
  pages={247--272},
  year={2011},
  publisher={Annual Reviews}
}

@article{li2006pid,
  title={PID control system analysis and design},
  author={Li, Yun and Ang, Kiam Heong and Chong, Gregory CY},
  journal={IEEE Control Systems Magazine},
  volume={26},
  number={1},
  pages={32--41},
  year={2006},
  publisher={IEEE}
}

@article{garcia1989model,
  title={Model predictive control: Theory and practice—A survey},
  author={Garcia, Carlos E and Prett, David M and Morari, Manfred},
  journal={Automatica},
  volume={25},
  number={3},
  pages={335--348},
  year={1989},
  publisher={Elsevier}
}

@article{mcnamara2004fluid,
  title={Fluid control using the adjoint method},
  author={McNamara, Antoine and Treuille, Adrien and Popovi{\'c}, Zoran and Stam, Jos},
  journal={ACM Transactions On Graphics (TOG)},
  volume={23},
  number={3},
  pages={449--456},
  year={2004},
  publisher={ACM New York, NY, USA}
}

@inproceedings{hwang2022solving,
  title={Solving pde-constrained control problems using operator learning},
  author={Hwang, Rakhoon and Lee, Jae Yong and Shin, Jin Young and Hwang, Hyung Ju},
  booktitle={Proceedings of the AAAI Conference on Artificial Intelligence},
  volume={36},
  number={4},
  pages={4504--4512},
  year={2022}
}

@inproceedings{xu2022constraints,
  title={Constraints penalized q-learning for safe offline reinforcement learning},
  author={Xu, Haoran and Zhan, Xianyuan and Zhu, Xiangyu},
  booktitle={Proceedings of the AAAI Conference on Artificial Intelligence},
  volume={36},
  number={8},
  pages={8753--8760},
  year={2022}
}

@inproceedings{liu2023constrained,
  title={Constrained decision transformer for offline safe reinforcement learning},
  author={Liu, Zuxin and Guo, Zijian and Yao, Yihang and Cen, Zhepeng and Yu, Wenhao and Zhang, Tingnan and Zhao, Ding},
  booktitle= icml,
  pages={21611--21630},
  year={2023},
  organization={PMLR}
}

@inproceedings{farahmand2017deep,
  title={Deep reinforcement learning for partial differential equation control},
  author={Farahmand, Amir-massoud and Nabi, Saleh and Nikovski, Daniel N},
  booktitle={2017 American Control Conference (ACC)},
  pages={3120--3127},
  year={2017},
  organization={IEEE}
}

@article{wang2025embodied,
  title={Embodied Co-Design for Rapidly Evolving Agents: Taxonomy, Frontiers, and Challenges},
  author={Wang, Yuxing and Chen, Zhiyu and Zhang, Tiantian and Yin, Qiyue and Chang, Yongzhe and Li, Zhiheng and Wang, Liang and Wang, Xueqian},
  journal={arXiv preprint arXiv:2512.04770},
  year={2025}
}

@article{hornby2001evolving,
  title={Evolving L-systems to generate virtual creatures},
  author={Hornby, Gregory S and Pollack, Jordan B},
  journal={Computers \& Graphics},
  volume={25},
  number={6},
  pages={1041--1048},
  year={2001},
  publisher={Elsevier}
}

@article{sims1994evolving,
  title={Evolving 3D morphology and behavior by competition},
  author={Sims, Karl},
  journal={Artificial life},
  volume={1},
  number={4},
  pages={353--372},
  year={1994}
}

@article{yuan2021transform2act,
  title={Transform2act: Learning a transform-and-control policy for efficient agent design},
  author={Yuan, Ye and Song, Yuda and Luo, Zhengyi and Sun, Wen and Kitani, Kris},
  journal={arXiv preprint arXiv:2110.03659},
  year={2021}
}

@article{lu2025bodygen,
  title={Bodygen: Advancing towards efficient embodiment co-design},
  author={Lu, Haofei and Wu, Zhe and Xing, Junliang and Li, Jianshu and Li, Ruoyu and Li, Zhe and Shi, Yuanchun},
  journal={arXiv preprint arXiv:2503.00533},
  year={2025}
}

@article{van2017neural,
  title={Neural discrete representation learning},
  author={Van Den Oord, Aaron and Vinyals, Oriol and others},
  journal=nips,
  volume={30},
  year={2017}
}

@article{vaswani2017attention,
  title={Attention is all you need},
  author={Vaswani, Ashish and Shazeer, Noam and Parmar, Niki and Uszkoreit, Jakob and Jones, Llion and Gomez, Aidan N and Kaiser, {\L}ukasz and Polosukhin, Illia},
  journal={Advances in neural information processing systems},
  volume={30},
  year={2017}
}

@article{konda1999actor,
  title={Actor-critic algorithms},
  author={Konda, Vijay and Tsitsiklis, John},
  journal= nips,
  volume={12},
  year={1999}
}

@article{schulman2017proximal,
  title={Proximal policy optimization algorithms},
  author={Schulman, John and Wolski, Filip and Dhariwal, Prafulla and Radford, Alec and Klimov, Oleg},
  journal={arXiv preprint arXiv:1707.06347},
  year={2017}
}

@article{schulman2015high,
  title={High-dimensional continuous control using generalized advantage estimation},
  author={Schulman, John and Moritz, Philipp and Levine, Sergey and Jordan, Michael and Abbeel, Pieter},
  journal={arXiv preprint arXiv:1506.02438},
  year={2015}
}

@inproceedings{burges2005learning,
  title={Learning to rank using gradient descent},
  author={Burges, Chris and Shaked, Tal and Renshaw, Erin and Lazier, Ari and Deeds, Matt and Hamilton, Nicole and Hullender, Greg},
  booktitle={Proceedings of the 22nd international conference on Machine learning},
  pages={89--96},
  year={2005}
}

@article{elrefaie2024drivaernet++,
  title={Drivaernet++: A large-scale multimodal car dataset with computational fluid dynamics simulations and deep learning benchmarks},
  author={Elrefaie, Mohamed and Morar, Florin and Dai, Angela and Ahmed, Faez},
  journal=nips,
  volume={37},
  pages={499--536},
  year={2024}
}

@article{sung2025blendednet++,
  title={BlendedNet++: A Large-Scale Blended Wing Body Aerodynamics Dataset and Benchmark},
  author={Sung, Nicholas and Spreizer, Steven and Elrefaie, Mohamed and Jones, Matthew C and Ahmed, Faez},
  journal={arXiv preprint arXiv:2512.03280},
  year={2025}
}

@article{he2025gardo,
  title={GARDO: Reinforcing Diffusion Models without Reward Hacking},
  author={He, Haoran and Ye, Yuxiao and Liu, Jie and Liang, Jiajun and Wang, Zhiyong and Yuan, Ziyang and Wang, Xintao and Mao, Hangyu and Wan, Pengfei and Pan, Ling},
  journal={arXiv preprint arXiv:2512.24138},
  year={2025}
}

@article{chen2025reinforcement,
  title={Reinforcement learning-based inverse design of composite films for spacecraft smart thermal control},
  author={Chen, Yongxing and Ji, Haining and Long, Peng and Liu, Bin and Wang, Yi and Ou, Yangyong and Deng, Cong and Huang, Yan and Wang, Junlong},
  journal={Physical Chemistry Chemical Physics},
  volume={27},
  number={15},
  pages={7753--7762},
  year={2025},
  publisher={Royal Society of Chemistry}
}

@article{jameson2003aerodynamic,
  title={Aerodynamic shape optimization using the adjoint method},
  author={Jameson, Antony},
  journal={Lectures at the Von Karman Institute, Brussels},
  volume={6},
  year={2003}
}

@article{lu2026fademem,
  title={FadeMem: Distance-Aware Memory Consolidation for Autoregressive Video Diffusion},
  author={Lu, Yu and Yang, Junjie and Koniusz, Piotr and Song, YuXin and Yang, Yi},
  journal={arXiv preprint arXiv:2606.10671},
  year={2026}
}

@article{lu2024exploiting,
  title={Exploiting unlabeled videos for video-text retrieval via pseudo-supervised learning},
  author={Lu, Yu and Quan, Ruijie and Zhu, Linchao and Yang, Yi},
  journal={IEEE Transactions on Image Processing},
  volume={33},
  pages={6748--6760},
  year={2024},
  publisher={IEEE}
}

@article{tan2026harnessing,
  title={Harnessing AI for Inverse Partial Differential Equation Problems: Past, Present, and Prospects},
  author={Tan, Zhentao and Hao, Yuze and Zou, Boyi and Long, Mingsheng and Yang, Yi and Bao, Gang},
  journal={arXiv preprint arXiv:2605.16966},
  year={2026}
}

@article{tan2026points,
  title={From points to edges: Edge-conditioned spectral operators for physics-sensitive pde learning},
  author={Tan, Zhentao and Quan, Ruijie and Yang, Yi},
  journal={arXiv preprint arXiv:2608.06894},
  year={2026}
}

@article{tan2026pde,
  title={PDE-JEPA: Predictive Representation Learning of Latent Dynamics Modeling for Parametric PDEs},
  author={Tan, Zhentao and Zhang, Jianrong and Quan, Ruijie and Yang, Yi},
  journal={arXiv preprint arXiv:2609.34715},
  year={2026}
}

@article{bao2026weak,
  title={Weak adversarial networks for interface optimal design problems under physical constraints},
  author={Bao, Gang and Wang, Dong and Zou, Boyi},
  journal={Inverse Problems and Imaging},
  volume={25},
  number={0},
  pages={133--157},
  year={2026},
  publisher={Inverse Problems and Imaging}
}

@article{bao2026shape,
  title={Shape Taylor expansion for wave scattering problems},
  author={Bao, Gang and Ma, Haoran and Lai, Jun and Li, Jingzhi},
  journal={SIAM Journal on Applied Mathematics},
  volume={86},
  number={2},
  pages={482--505},
  year={2026},
  publisher={SIAM}
}


\end{document}